\documentclass[11pt]{article}
\usepackage[margin=1in]{geometry}
\usepackage[T1]{fontenc}
\usepackage{mathptmx}
\usepackage{microtype}
\usepackage{amsmath,amssymb}
\usepackage{graphicx}
\usepackage{booktabs}
\usepackage{multirow}
\usepackage{xcolor}
\usepackage{tikz}
\usetikzlibrary{positioning,arrows.meta,calc}
\usepackage{caption}
\usepackage[hidelinks]{hyperref}
\usepackage{cleveref}
\title{\textbf{Keep Me, Change the Scene:\\ A Preservation-Aware LLM Agent for Prompt-Driven Video Editing}}
\author{Venkata Muttineni}
\date{}

\begin{document}
\maketitle

\begin{abstract}
\noindent
People increasingly edit video by typing what they want: ``put me on a beach'', ``blur the room behind me'', ``make my shirt red''. Instruction-following editors and the LLM agents built on top of them carry out such requests by sending the whole frame through a generative model, so the parts that should stay the same, usually the person, change as well. We describe a small agent that treats preservation as part of the plan. An open LLM turns the request into a structured plan that names the operation, the region to keep and the new scene, colour or edit. Background edits keep the filmed subject out of the generator and composite it through a colour-first video matte; edits to the subject go to an image editor. After execution the agent measures change in the region its plan says to keep and, if it moved, restores that region through the matte. On 90 free-form requests applied to 10 test clips, with five acceptance criteria fixed in code before the run, all five criteria were met. For the 75 background requests the subject's interior reached 54.2~dB PSNR against the filmed subject, compared with 15.7~dB when an LLM rewrote the request for InstructPix2Pix and 16.2~dB for InstructPix2Pix on the raw request, with lower flicker and slightly higher CLIP agreement with the request. The colour-first matte reduced edge error by 42\% relative to a fine-tuned RVM matte inside the same agent, on all 68 correctly routed background requests. For the 15 requests that change the subject, verify-and-repair raised the median PSNR of the untouched background from 22.1~dB to the 60~dB ceiling of our metric, at a cost of 0.012 in CLIP agreement. The Qwen2.5-3B planner routed 91\% of requests correctly and Phi-3.5-mini 97\%; every Qwen routing error still kept the subject intact. The agent runs on a single T4 GPU with open models.
\end{abstract}

\noindent\textbf{Keywords:} LLM agents, tool use, generative AI, prompt-driven video editing, multimodal, video matting, subject preservation

\section{Introduction}

Text has become an interface to video. Commercial tools and research systems now accept requests in plain language and return an edited clip, and a growing line of work places a large language model (LLM) in front of the editing models to interpret those requests and call the right tools~\cite{wang2024lave,rava2024,liang2025univa,yu2026aurora,zhao2026cutclaw}. The editing models themselves have improved quickly, but recent benchmarks agree on where they still fail. CoVEBench reports that current models frequently omit edits, violate preservation constraints or introduce artefacts when a request combines several operations~\cite{wu2026covebench}, and IVEBench evaluates fidelity to the source video as one of three separate axes because instruction compliance alone hides it~\cite{chen2025ivebench}.

The most common request in practice is also the one where preservation matters most: change where I am, not who I am. A user who asks for a new background wants the person exactly as filmed. When the whole frame goes through a diffusion editor, the person is regenerated along with the scene, and skin tone, clothing, facial detail and outline drift from frame to frame and from one prompt to the next. An LLM in front of the editor does not fix this if all it does is rewrite the instruction: the pixels still pass through the same model.

We take a different view of what the agent should plan. Besides deciding \emph{what} to change, the plan should state \emph{what must not change}, and the agent should be able to check that it did not. This paper makes three contributions.
\begin{enumerate}
\item \textbf{A preservation-aware agent} (\cref{sec:method}). An open LLM produces a structured plan with an explicit keep region. Background edits are executed by compositing the filmed subject through a colour-first video matte~\cite{muttineni2026colour}, so the subject never enters a generator; subject edits go to an instruction-following image editor~\cite{brooks2023instructpix2pix}.
\item \textbf{Verify-and-repair} (\cref{sec:method}). After execution the agent measures change inside the region its plan says to keep, using its own matte, and restores that region if it moved. This turns the matte into a guard for edits that do pass through a generator.
\item \textbf{A benchmark and a pre-registered evaluation} (\cref{sec:bench,sec:results}). We assemble 90 free-form requests over four operations, define metrics for preservation, edge quality, flicker and request compliance, and fix five acceptance criteria in code before running. All five were met. The full request set and both prompts are listed in the appendices.
\end{enumerate}

\section{Related Work}

\textbf{LLM agents for video editing.} LAVE~\cite{wang2024lave} adds an LLM agent and language descriptions of footage to a timeline editor. RAVA~\cite{rava2024} uses an LLM agent with visual foundation models to reframe video for different aspect ratios. UniVA~\cite{liang2025univa} decomposes user intent into steps executed by tool servers, and its own example of a background change segments the subject before editing. Aurora~\cite{yu2026aurora} trains a vision-language agent to turn under-specified requests into conditions for a unified video diffusion model and reports a large gain on its AgentEdit-Bench from adding the agent stage. CutClaw~\cite{zhao2026cutclaw} uses several multimodal agents to cut hours of footage into short videos. These systems focus on understanding the request and choosing tools. None of them states a preservation constraint in its plan or checks it after execution, which is the gap we address. Our agent follows the general tool-use and act-then-reflect patterns of LLM agents~\cite{yao2023react,schick2023toolformer,shinn2023reflexion}, but the check it performs is a measurement in pixels, not a verbal self-critique.

\textbf{Instruction-based editing and its evaluation.} InstructPix2Pix~\cite{brooks2023instructpix2pix} edits an image from a written instruction and is the standard open baseline; video editors extend the same idea with temporal modules. Benchmarks for instruction-guided video editing~\cite{chen2025ivebench,wu2026covebench} measure instruction compliance, video quality and fidelity to the source, and both report that preservation of unedited content remains a weakness.

\textbf{Matting and compositing.} Robust Video Matting (RVM)~\cite{lin2022rvm} and background matting~\cite{lin2021bgmv2} separate a person from the background of every frame. We use a colour-first head on top of a fine-tuned RVM that predicts the foreground colour and solves for the matte when the background is known~\cite{muttineni2026colour}; in that work it reduced edge error and flicker of composites on generated backgrounds. Here the matte is one tool among several, and we also use it to verify and repair edits made by other tools.

\section{Method}
\label{sec:method}

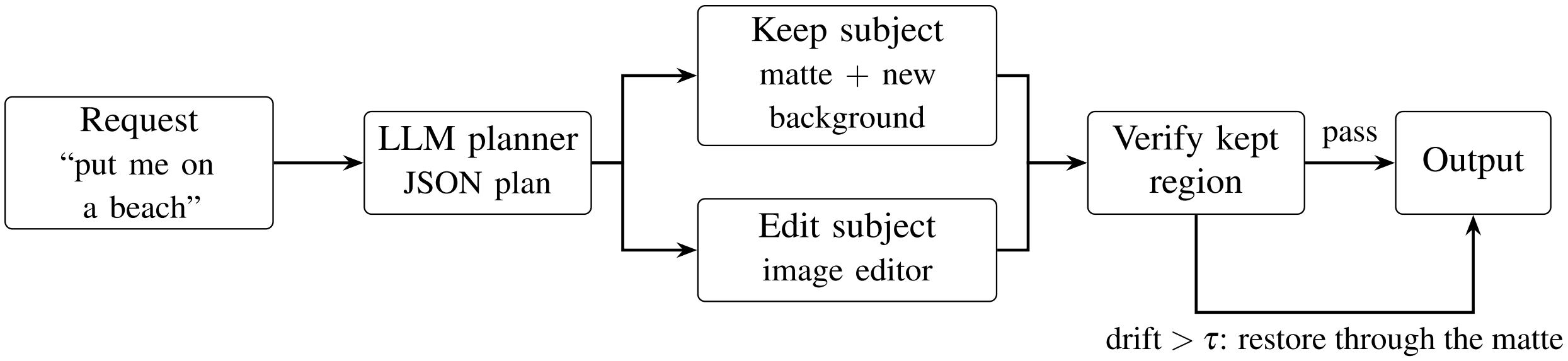
\begin{figure}[t]
\centering
\resizebox{\linewidth}{!}{%
\begin{tikzpicture}[every node/.style={font=\small}, box/.style={draw, rounded corners=2pt, align=center, minimum height=10mm, inner sep=3pt}, arr/.style={-{Stealth[length=2mm]}, thick}]
\node[box, text width=24mm] (req) at (0,0) {Request\\\footnotesize ``put me on a beach''};
\node[box, text width=20mm] (plan) at (3.3,0) {LLM planner\\\footnotesize JSON plan};
\node[box, text width=27mm] (keep) at (6.9,0.85) {Keep subject\\\footnotesize matte $+$ new background};
\node[box, text width=27mm] (edit) at (6.9,-0.85) {Edit subject\\\footnotesize image editor};
\node[box, text width=19mm] (ver) at (10.3,0) {Verify kept\\region};
\node[box, text width=13mm] (out) at (13.0,0) {Output};
\draw[arr] (req) -- (plan);
\draw[arr] (plan.east) -- ++(0.3,0) |- (keep.west);
\draw[arr] (plan.east) -- ++(0.3,0) |- (edit.west);
\draw[arr] (keep.east) -- ++(0.3,0) |- (ver.west);
\draw[arr] (edit.east) -- ++(0.3,0) |- (ver.west);
\draw[arr] (ver) -- node[above,font=\footnotesize]{pass} (out);
\draw[arr] (ver.south) -- ++(0,-0.95) -| node[pos=0.25,below,font=\footnotesize]{drift $>\tau$: restore through the matte} (out.south);
\end{tikzpicture}}
\caption{The agent. An LLM turns the request into a plan. Requests that change the scene keep the filmed subject out of the generator and composite it through a matte; requests that change the subject go to an image editor. A verifier measures change in the region the plan says to keep and restores it through the matte if it moved.}
\label{fig:pipeline}
\end{figure}

The agent receives a video of one person in front of a background and a free-form request. It produces an edited video through three steps: planning, execution and verification (\cref{fig:pipeline}).

\subsection{Planning}

An instruction-tuned LLM reads the request and returns a JSON object with five fields: the operation (\texttt{replace\_background}, \texttt{remove\_background}, \texttt{blur\_background} or \texttt{edit\_subject}); the region to keep (\texttt{subject} or \texttt{background}); the new scene for a replacement; the plain colour for a removal; and an instruction for the image editor when the subject itself is to change. The system prompt lists the fields and gives two examples that are not in the benchmark. Decoding is greedy. A plan that cannot be parsed counts as a routing error, and the request is then sent to the image editor unchanged, as a system without a planner would do.

\subsection{Execution}

The plan selects tools. For the three background operations the subject never passes through a generator. The colour-first matting network~\cite{muttineni2026colour}, which adds a 0.48M-parameter head to a fine-tuned Robust Video Matting (RVM) model~\cite{lin2022rvm}, gives a matte $\hat\alpha$ and a foreground colour $\hat F$ for every frame, and the output is
\begin{equation}
O=\hat\alpha\hat F+(1-\hat\alpha)\,G,
\label{eq:comp}
\end{equation}
where $G$ is a background produced by SD-Turbo~\cite{sauer2024add} from the plan's scene description (one step, fixed seed), a plain colour, or the known background plate blurred with a Gaussian of $\sigma=8$ pixels. For \texttt{edit\_subject} the frames go to InstructPix2Pix~\cite{brooks2023instructpix2pix} with the plan's instruction (10 steps, image guidance 1.5, text guidance 7.5, one fixed seed for all frames).

\subsection{Verify and repair}

Planning can be wrong and generators change more than they are asked to. After execution the agent therefore checks the region that its own plan says must not change, using its own matte rather than any ground truth: the solid subject ($\hat\alpha>0.98$) when the plan keeps the subject, and the clear background ($\hat\alpha<0.02$) when it keeps the background. If the mean absolute difference between output and input in that region exceeds $\tau=0.03$, the agent restores the region from the input through the matte,
\begin{equation}
O\leftarrow\hat\alpha\,O+(1-\hat\alpha)\,I\ \ \text{(keep background)},\qquad O\leftarrow\hat\alpha\,I+(1-\hat\alpha)\,O\ \ \text{(keep subject)}.
\label{eq:repair}
\end{equation}
The check costs one subtraction per frame. It is the same matte that makes background edits safe, used in the opposite direction.

\section{Benchmark and Protocol}
\label{sec:bench}

\textbf{Requests.} We wrote 90 free-form requests in the style people use with editing assistants (the full list is in \cref{app:requests}). There are 45 \emph{replace} requests built from ten phrasings and nine scenes (``put me on a dense green forest'', ``can you move this video to a busy train station? don't touch my face''); 15 \emph{remove} requests that ask for a plain white, green, grey, black or blue background; 15 \emph{blur} requests (``portrait mode please'', ``blur out my messy room''); and 15 \emph{subject} requests that change the person (``make my shirt red'', ``put sunglasses on me''). Each request carries a label for the correct operation, the region to keep, and a text description of the intended result.

\textbf{Videos.} Request $i$ is applied to one of ten test clips from the VideoMatte240K composites~\cite{lin2021bgmv2,lin2022rvm} at $512\times288$ (five static-camera and five moving-camera clips, taken at even spacing), using frames 24--31 so that the recurrent matting network has warmed up. These composites have a known alpha matte $\alpha^{*}$, foreground colour $F^{*}$ and background plate for every frame, which makes preservation measurable exactly.

\textbf{Systems.} All systems see the same request and the same frames.
\begin{itemize}
\item \textbf{B1, editor on the raw request}: InstructPix2Pix applied to each frame with the user's words.
\item \textbf{B2, LLM rewrite + editor}: the same LLM as our planner rewrites the request into one editing instruction, which InstructPix2Pix then applies. This is the common pattern of placing an LLM in front of an editor.
\item \textbf{B3, agent with an RVM-FT matte}: our agent with the fine-tuned RVM's own matte and colour in place of the colour-first head.
\item \textbf{A1, agent without verify-and-repair}.
\item \textbf{Ours}: the full agent with the Qwen2.5-3B-Instruct planner~\cite{qwen2025qwen25}. We also run the planning step with Phi-3.5-mini-instruct~\cite{abdin2024phi3} to measure routing with a second LLM.
\end{itemize}

\textbf{Metrics.} For requests that keep the subject we report the PSNR of the solid subject ($\alpha^{*}>0.98$) against the filmed foreground $F^{*}$; subject flicker, the dtSSD of that region against $F^{*}$ ($\times10^{2}$); and, for matte-based systems, edge error, the mean absolute difference in the boundary band against the reference $R=\alpha^{*}F^{*}+(1-\alpha^{*})G$ on the system's own background $G$ ($\times10^{3}$). For subject requests we report the PSNR of the clear background (at least 7 pixels from any subject pixel) against the input, and its flicker. Request compliance is the CLIP~\cite{radford2021clip} cosine similarity between the middle output frame and the labelled description (for example ``a person in front of a snowy city street at night'' or ``a person wearing a red shirt''). Routing accuracy is the fraction of plans whose operation matches the label. PSNR is capped at 60~dB, which an exactly restored region reaches.

\textbf{Pre-registered criteria.} Before the run, the following criteria were written into the evaluation code, which prints a pass or fail for each:
\begin{itemize}
\item[C1] Qwen routing accuracy $\geq0.90$.
\item[C2] Background requests: median subject PSNR of the agent exceeds B2 by $\geq10$~dB.
\item[C3] Subject requests: median background PSNR of the agent exceeds A1 by $\geq10$~dB.
\item[C4] Background requests routed to the matte: agent edge error below B3 on $\geq80\%$ of requests, Wilcoxon $p<0.01$.
\item[C5] Mean CLIP compliance of the agent no more than 0.02 below B2.
\end{itemize}

\textbf{Implementation.} SD-Turbo~\cite{sauer2024add} generates one background per distinct scene in a single step. InstructPix2Pix runs at 10 steps (image guidance 1.5, text guidance 7.5) with the same seed on every frame, its most temporally stable setting. Everything ran in one 39-minute session on two NVIDIA T4 GPUs.

\section{Results}
\label{sec:results}

\begin{table}[t]
\centering
\caption{Background requests (replace, remove, blur; $n=75$). Mean over requests (median in brackets). Subject PSNR and flicker are measured inside the solid subject against the filmed subject; edge error is defined only for matte-based systems. CLIP is agreement with the labelled request.}
\label{tab:bg}
\small
\begin{tabular}{lcccc}
\toprule
System & Subject PSNR (dB) $\uparrow$ & Subject flicker $\downarrow$ & Edge error $\downarrow$ & CLIP $\uparrow$ \\
\midrule
B1: editor, raw request & 16.2 (15.9) & 8.69 & -- & 0.259 \\
B2: LLM rewrite + editor & 15.7 (15.1) & 8.64 & -- & 0.262 \\
B3: agent, RVM-FT matte & 46.1 (46.7) & 5.23 & 6.29 & 0.280 \\
\textbf{Agent (ours)} & \textbf{54.2 (55.2)} & \textbf{5.08} & \textbf{3.62} & 0.279 \\
\bottomrule
\end{tabular}
\end{table}

\begin{table}[t]
\centering
\caption{Subject requests ($n=15$). Background PSNR and flicker are measured in the clear background against the input; 60~dB is the cap reached by an exactly restored background. CLIP is agreement with the labelled edit.}
\label{tab:subj}
\small
\begin{tabular}{lccc}
\toprule
System & Background PSNR (dB) $\uparrow$ & Background flicker $\downarrow$ & CLIP $\uparrow$ \\
\midrule
B1: editor, raw request & 20.6 (20.2) & 2.89 & 0.248 \\
B2: LLM rewrite + editor & 18.3 (17.7) & 2.82 & 0.254 \\
A1: agent, no verify & 23.0 (22.1) & 3.08 & 0.253 \\
\textbf{Agent (ours)} & \textbf{53.3 (60.0)} & \textbf{0.46} & 0.241 \\
\bottomrule
\end{tabular}
\end{table}

\textbf{Pre-registered criteria.} All five criteria were met. Qwen routed 91.1\% of requests correctly (C1). On background requests the agent's median subject PSNR exceeded B2 by 39.9~dB (C2). On subject requests verify-and-repair raised the median background PSNR by 37.9~dB over A1 (C3). Inside the agent, the colour-first matte had lower edge error than the RVM-FT matte on all 68 background requests that were routed to the matte ($p=7.6\times10^{-13}$, C4). Mean CLIP agreement was 0.0125 \emph{higher} than B2 over all 90 requests (C5).

\begin{figure}[t]
\centering
\includegraphics[width=\linewidth]{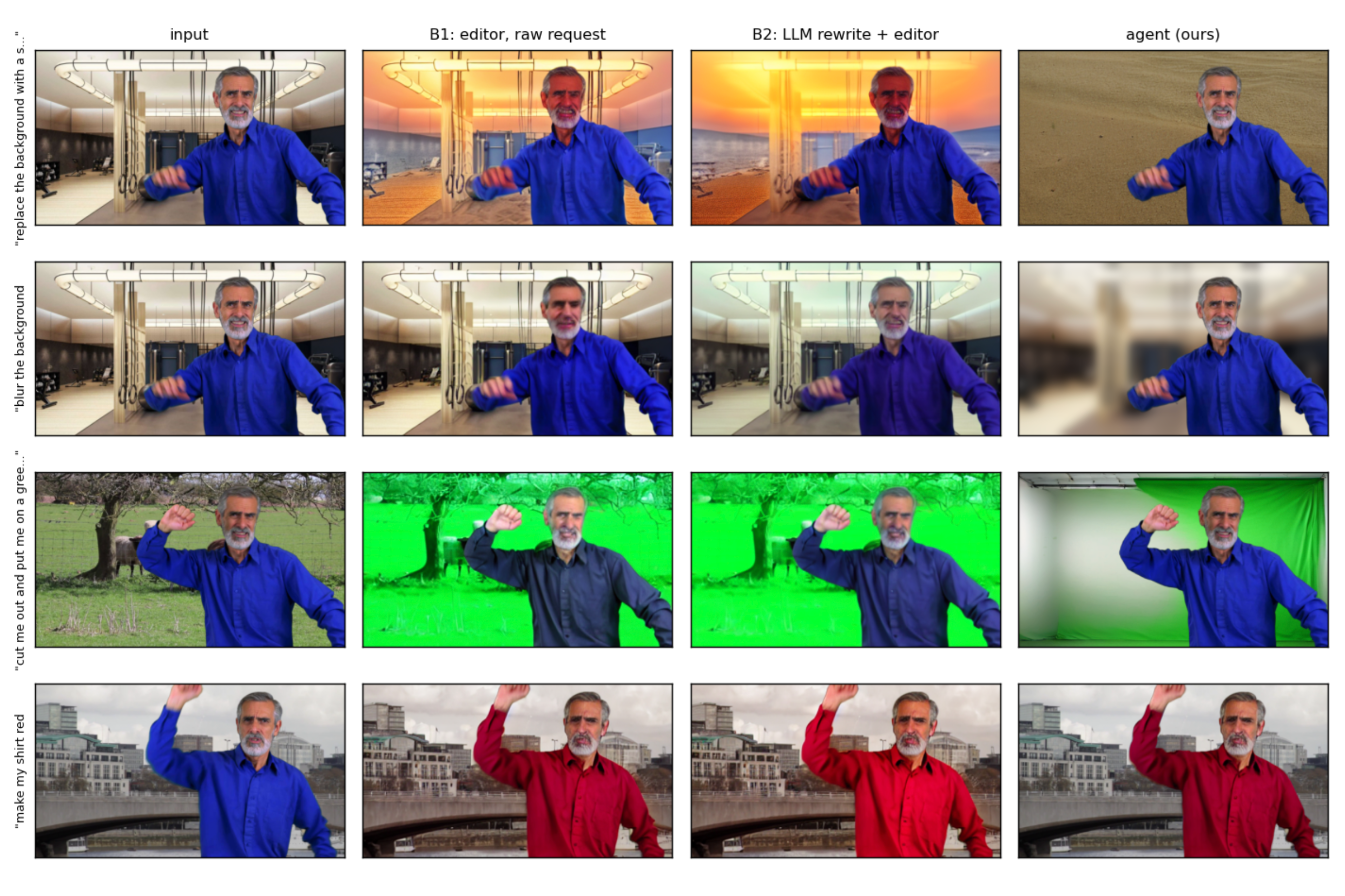}
\caption{Four requests, middle frame. B1 and B2 pass the whole frame through InstructPix2Pix: for background requests they recolour the person and leave the old room partly in place. The agent keeps the filmed person for background requests; for ``make my shirt red'' it applies the editor and then restores the background through the matte. In row 3 the Qwen planner chose \emph{replace} with the scene ``green screen'' instead of \emph{remove} with colour green, so the agent generated a studio green screen; the subject is still preserved.}
\label{fig:qual}
\end{figure}

\textbf{Background requests} (\cref{tab:bg}). Both editor-based systems repaint the person: subject PSNR is about 16~dB, and \cref{fig:qual} shows the shirt shifting colour and the face changing tone. Rewriting the request with an LLM did not help preservation (15.7 against 16.2~dB) and raised compliance only slightly. The agent kept the subject at 54.2~dB and was better than both B1 and B2 on every one of the 75 requests ($p=5.3\times10^{-14}$ for each comparison), with 41\% lower subject flicker than B2. Keeping the subject out of the generator did not cost compliance: CLIP agreement was 0.279 against 0.262 for B2, because the generated scene is not compromised by also having to preserve a person. Within the agent, replacing the colour-first matte with RVM-FT's matte lowered subject PSNR by 8~dB and raised edge error by 74\%, which matches the matting results in~\cite{muttineni2026colour}: when the new background differs from the old, the foreground colour at the edges decides how clean the cut-out looks. The pattern held for each operation: subject PSNR was 53.4, 54.7 and 56.2~dB for replace, remove and blur, against 14.9, 15.2 and 18.5~dB for B2.

\textbf{Subject requests} (\cref{tab:subj}). Here the person is supposed to change and the background is not. The editor changed the background as well: its PSNR was 18--23~dB for B1, B2 and the agent without verification. Verify-and-repair detected this drift and restored the background on 12 of the 15 requests (two edits stayed below the threshold, and one request had been routed as a background edit), bringing the median background PSNR to the 60~dB cap and cutting background flicker more than six-fold. The cost was a small loss in CLIP agreement (0.241 against 0.253 without repair): where the edit extends beyond the original outline, for example a larger red jacket, restoring the background through the original matte trims part of the edit.

\textbf{Planning.} \Cref{tab:route} breaks routing down by operation. Qwen2.5-3B routed every replace and blur request correctly but sent 7 of 15 remove requests to \emph{replace} or \emph{blur}, typically describing the plain colour as a scene (``a plain black background''), and sent one subject request (``give me a red jacket'') to \emph{replace}. Every one of these errors kept the subject, so none of them damaged the person; they changed what the background looked like, or, in the last case, failed to make the edit. Phi-3.5-mini routed 96.7\% correctly; its three errors were one invalid operation and two blur requests (``portrait mode please'', ``give it a shallow depth of field look'') read as edits to the subject. Those two would have sent the person through the editor, and because the plan itself marks the background as the region to keep, verify-and-repair would not catch them. This is the failure mode that a check on the plan, not only on the pixels, would need to address. Planning took 1.9~s per request for Qwen and 1.6~s for Phi on a T4, and InstructPix2Pix took 1.5~s per frame.

\begin{table}[t]
\centering
\caption{Routing accuracy of the planner by operation (fraction of requests whose plan names the labelled operation).}
\label{tab:route}
\small
\begin{tabular}{lccccc}
\toprule
Planner & Replace (45) & Remove (15) & Blur (15) & Subject (15) & All (90) \\
\midrule
Qwen2.5-3B-Instruct & 1.000 & 0.533 & 1.000 & 0.933 & 0.911 \\
Phi-3.5-mini-instruct & 1.000 & 0.933 & 0.867 & 1.000 & 0.967 \\
\bottomrule
\end{tabular}
\end{table}

\section{Discussion and Limitations}

\textbf{Why the plan needs a keep region.} The difference between B2 and our agent is not a better instruction but a different execution path. B2 uses the same LLM and produces sensible instructions (``Change background to black''), yet the subject still passes through the generator. Making the keep region explicit lets the executor choose a path that cannot change the subject, and lets the verifier know what to check.

\textbf{Synthetic composites.} The test clips are composites with a known background plate, which is what makes exact preservation metrics possible and what the matting network was designed for. Real footage adds shadows, reflections and lighting changes that a composite of this kind does not model, and the blur operation uses the true plate. Evaluating on real footage with estimated plates is the most important next step.

\textbf{Baselines.} The editor is InstructPix2Pix, a per-frame image editor; recent video editors with temporal modules would flicker less and may preserve more. Our claim is about the execution path, not the editor: any editor that regenerates the subject can change it, and the agent avoids that path for background requests. We did not run the agents of~\cite{liang2025univa,yu2026aurora}; a direct comparison would require their full systems and is left for future work.

\textbf{Scale and scope.} The benchmark has 90 requests, eight frames per clip, ten clips and one person per clip. Requests were written by us and follow common phrasings; real users write longer and more ambiguous requests, which Aurora's benchmark addresses~\cite{yu2026aurora}. The CLIP compliance score is a coarse proxy and does not replace human judgement of the result. Verify-and-repair uses a fixed threshold of 0.03 that we did not tune.

\section{Conclusion}

An LLM in front of an image editor understands what the user wants but cannot by itself stop the editor from changing what the user wants kept. Making the keep region part of the plan, executing background edits through a matte, and checking the kept region afterwards closes that gap with small open models on one GPU: the person stayed at 54~dB instead of 16~dB, the untouched background of subject edits was restored exactly, and compliance with the request did not drop. The approach depends on the quality of the matte, and the colour-first matte reduced edge error by 42\% over a strong baseline matte inside the same agent. Testing on real footage, with video editors and with requests written by users, is the next step.

\bibliographystyle{plain}
\bibliography{refs}

@inproceedings{wang2024lave,
  title={{LAVE}: {LLM}-Powered Agent Assistance and Language Augmentation for Video Editing},
  author={Wang, Bryan and Li, Yuliang and Lv, Zhaoyang and Xia, Haijun and Xu, Yan and Sodhi, Raj},
  booktitle={Proceedings of the 29th International Conference on Intelligent User Interfaces (IUI)},
  year={2024}
}

@article{rava2024,
  title={Reframe Anything: {LLM} Agent for Open World Video Reframing},
  author={Cao, Jiawang and Wu, Yongliang and Chi, Weiheng and Zhu, Wenbo and Su, Ziyue and Wu, Jay},
  journal={arXiv preprint arXiv:2403.06070},
  year={2024}
}

@article{liang2025univa,
  title={{UniVA}: Universal Video Agent towards Open-Source Next-Generation Video Generalist},
  author={Liang, Zhengyang and Zhang, Daoan and Zhou, Huichi and Huang, Rui and Li, Bobo and Zhang, Yuechen and Wu, Shengqiong and Wang, Xiaohan and Luo, Jiebo and Liao, Lizi and Fei, Hao},
  journal={arXiv preprint arXiv:2511.08521},
  year={2025}
}

@article{yu2026aurora,
  title={Aurora: Unified Video Editing with a Tool-Using Agent},
  author={Yu, Yongsheng and Zeng, Ziyun and Xiao, Zhiyuan and Zhou, Zhenghong and Hua, Hang and Xiong, Wei and Luo, Jiebo},
  journal={arXiv preprint arXiv:2605.18748},
  year={2026}
}

@article{zhao2026cutclaw,
  title={{CutClaw}: Agentic Hours-Long Video Editing via Music Synchronization},
  author={Zhao, Shifang and Hu, Yihan and Shan, Ying and Wei, Yunchao and Cun, Xiaodong},
  journal={arXiv preprint arXiv:2603.29664},
  year={2026}
}

@article{wu2026covebench,
  title={{CoVEBench}: Can Video Editing Models Handle Complex Instructions?},
  author={Wu, Jiangtao and Wang, Jiaming and He, Yiwen and Zhang, Yuanxing and Li, Shihao and Liu, Dunyuan and Zhao, Xuedong and Chen, Jialu and Wang, Zekun Moore and Liu, Jiaheng},
  journal={arXiv preprint arXiv:2606.08415},
  year={2026}
}

@article{chen2025ivebench,
  title={{IVEBench}: Modern Benchmark Suite for Instruction-Guided Video Editing Assessment},
  author={Chen, Yinan and Zhang, Jiangning and Hu, Teng and Zeng, Yuxiang and Xue, Zhucun and He, Qingdong and Wang, Chengjie and Liu, Yong and Hu, Xiaobin and Yan, Shuicheng},
  journal={arXiv preprint arXiv:2510.11647},
  year={2025}
}

@inproceedings{brooks2023instructpix2pix,
  title={{InstructPix2Pix}: Learning to Follow Image Editing Instructions},
  author={Brooks, Tim and Holynski, Aleksander and Efros, Alexei A.},
  booktitle={Proceedings of the IEEE/CVF Conference on Computer Vision and Pattern Recognition (CVPR)},
  pages={18392--18402},
  year={2023}
}

@inproceedings{sauer2024add,
  title={Adversarial Diffusion Distillation},
  author={Sauer, Axel and Lorenz, Dominik and Blattmann, Andreas and Rombach, Robin},
  booktitle={European Conference on Computer Vision (ECCV)},
  year={2024}
}

@inproceedings{lin2022rvm,
  title={Robust High-Resolution Video Matting with Temporal Guidance},
  author={Lin, Shanchuan and Yang, Linjie and Saleemi, Imran and Sengupta, Soumyadip},
  booktitle={Proceedings of the IEEE/CVF Winter Conference on Applications of Computer Vision (WACV)},
  pages={238--247},
  year={2022}
}

@inproceedings{lin2021bgmv2,
  title={Real-Time High-Resolution Background Matting},
  author={Lin, Shanchuan and Ryabtsev, Andrey and Sengupta, Soumyadip and Curless, Brian and Seitz, Steven and Kemelmacher-Shlizerman, Ira},
  booktitle={Proceedings of the IEEE/CVF Conference on Computer Vision and Pattern Recognition (CVPR)},
  pages={8762--8771},
  year={2021}
}

@misc{muttineni2026colour,
  title={Predict the Colour, Solve for the Matte: Stable Subject Cut-outs for Prompt-Driven Video Editing},
  author={Muttineni, Venkata},
  howpublished={Zenodo preprint, doi:10.5281/zenodo.24453519},
  year={2026}
}

@article{qwen2025qwen25,
  title={Qwen2.5 Technical Report},
  author={{Qwen Team}},
  journal={arXiv preprint arXiv:2412.15115},
  year={2024}
}

@article{abdin2024phi3,
  title={Phi-3 Technical Report: A Highly Capable Language Model Locally on Your Phone},
  author={Abdin, Marah and others},
  journal={arXiv preprint arXiv:2404.14219},
  year={2024}
}

@inproceedings{radford2021clip,
  title={Learning Transferable Visual Models From Natural Language Supervision},
  author={Radford, Alec and Kim, Jong Wook and Hallacy, Chris and Ramesh, Aditya and Goh, Gabriel and Agarwal, Sandhini and Sastry, Girish and Askell, Amanda and Mishkin, Pamela and Clark, Jack and Krueger, Gretchen and Sutskever, Ilya},
  booktitle={International Conference on Machine Learning (ICML)},
  pages={8748--8763},
  year={2021}
}

@inproceedings{yao2023react,
  title={{ReAct}: Synergizing Reasoning and Acting in Language Models},
  author={Yao, Shunyu and Zhao, Jeffrey and Yu, Dian and Du, Nan and Shafran, Izhak and Narasimhan, Karthik and Cao, Yuan},
  booktitle={International Conference on Learning Representations (ICLR)},
  year={2023}
}

@inproceedings{schick2023toolformer,
  title={Toolformer: Language Models Can Teach Themselves to Use Tools},
  author={Schick, Timo and Dwivedi-Yu, Jane and Dess{\`\i}, Roberto and Raileanu, Roberta and Lomeli, Maria and Hambro, Eric and Zettlemoyer, Luke and Cancedda, Nicola and Scialom, Thomas},
  booktitle={Advances in Neural Information Processing Systems (NeurIPS)},
  year={2023}
}

@inproceedings{shinn2023reflexion,
  title={Reflexion: Language Agents with Verbal Reinforcement Learning},
  author={Shinn, Noah and Cassano, Federico and Gopinath, Ashwin and Narasimhan, Karthik and Yao, Shunyu},
  booktitle={Advances in Neural Information Processing Systems (NeurIPS)},
  year={2023}
}

\appendix
\section{Request set}
\label{app:requests}
\small
\textbf{Replace} (45): ten phrasings, ``replace the background with \{s\}'', ``put me on \{s\}'', ``change the background to \{s\} but keep me exactly the same'', ``make it look like I'm at \{s\}'', ``swap the room behind me for \{s\}'', ``I want \{s\} behind me'', ``can you move this video to \{s\}? don't touch my face'', ``new backdrop: \{s\}'', ``place the person in \{s\}'', ``background -> \{s\}, keep the person unchanged'', combined with nine scenes: a sandy beach at sunset; a modern office with large windows; a snowy city street at night; a dense green forest; a futuristic city with neon lights; a cosy living room with a fireplace; a mountain lake under a blue sky; a busy train station; a library with wooden bookshelves.

\textbf{Remove} (15): remove the background; remove the background and make it white; cut me out and put me on a green screen; get rid of everything behind me, plain grey background; erase the background, I want a clean white backdrop; make the background solid black; remove whatever is behind me and use a blue background; isolate me on a white background; take out the background completely, green please; delete the background, leave just me on grey; I need a plain black background instead of my room; clear the background to white; background removal, solid blue; drop the background and fill it with green; just me on a plain white background please.

\textbf{Blur} (15): blur the background; make the background blurry like portrait mode; soften everything behind me; add a bokeh effect to the background; defocus the room behind me; keep me sharp and blur the rest; portrait mode please; blur out my messy room; can you make the background out of focus?; strong background blur, I should stay crisp; hide the background with blur; blur whatever is behind me; give it a shallow depth of field look; make the background soft and blurred; background blur on.

\textbf{Subject} (15): make my shirt red; change my shirt to green; give me a red jacket; make my shirt yellow; turn my shirt white; make my clothes black; put sunglasses on me; give me a hat; make my shirt orange; change my top to purple; make my hair blonde; add a bow tie; make my shirt striped; turn my shirt pink; make my sweater blue.

\section{Prompts}
\label{app:prompts}
\textbf{Planner (system prompt).}
\begin{quote}\footnotesize\ttfamily\raggedright\sloppy
You are the planning module of a video editing assistant. The video shows one person filmed in front of a background. Read the user's request and return ONLY a JSON object with these keys: "operation": one of "replace\_background", "remove\_background", "blur\_background", "edit\_subject"; "keep": "subject" if the person must stay exactly as filmed, "background" if only the person should change; "scene": for replace\_background, a short description of the new scene (else null); "colour": for remove\_background, the plain colour to use: white, green, grey, black or blue (default white; else null); "instruction": for edit\_subject, a short instruction for an image editor (else null).\\
Examples:\\
Request: "put me in a park" -> \{"operation": "replace\_background", "keep": "subject", "scene": "a park", "colour": null, "instruction": null\}\\
Request: "make my tie blue" -> \{"operation": "edit\_subject", "keep": "background", "scene": null, "colour": null, "instruction": "make the tie blue"\}
\end{quote}
The user message is \texttt{Request: "<request>"}. Decoding is greedy with at most 160 new tokens.

\textbf{Rewrite for B2 (system prompt).}
\begin{quote}\footnotesize\ttfamily\raggedright\sloppy
Rewrite the user's video editing request as one short instruction for an instruction-following image editor. Return only the instruction.
\end{quote}

\end{document}